\documentclass[letterpaper, 10 pt, conference]{ieeeconf}

\IEEEoverridecommandlockouts
\usepackage[T1]{fontenc}
\usepackage{graphicx}
\usepackage{amsmath,amssymb}
\usepackage{booktabs}
\usepackage{xcolor}
\usepackage{cite}

\usepackage[hidelinks]{hyperref}
 
\title{\LARGE \bf
Zero-shot Puncture Detection for Soft Robots with a Single IMU
}

\author{Tejonidhi R. Deshpande$^{1,*}$, Rishabh Goel$^{1,*}$, Yunzhi Li$^{2}$, Xiaonan Huang$^{3}$, Yaman Sangar$^{1}$,\\
Josiah Hester$^{1}$ and Tingyu Cheng$^{4}$
\thanks{$^{*}$Equal Contributions.}%
\thanks{$^{1}$Tejonidhi, Rishabh, Yaman, and Josiah are with the School of Interactive Computing, College of Computing, Georgia Institute of Technology, Atlanta, GA, USA}%
\thanks{$^{2}$Yunzhi is with the Human-Computer Interaction Institute, Carnegie Mellon University, Pittsburgh, PA, USA}%
\thanks{$^{3}$Xiaonan is with the Department of Robotics, University of Michigan, Ann Arbor, MI, USA}%
\thanks{$^{4}$Tingyu is with the Department of Computer Science and Engineering,
        University of Notre Dame, St. Joseph County, IN, USA
        {\tt\small tcheng2@nd.edu}}%
}

\begin{document}

\maketitle
\thispagestyle{empty}
\pagestyle{empty}

\begin{abstract}
Soft robots promise safe and compliant interaction. With applications ranging from surgical robotics to search and rescue, these machines often encounter rough interaction with their environment. Soft silicone pneumatic actuators are particularly well suited for powering these systems, providing smooth, flexible, and adaptive movement. While they are inherently adaptable, they remain vulnerable to punctures, which can alter their morphology and disrupt control, limiting their use in real-world environments. To address this, one must identify the punctured chamber so recovery measures can be performed. We demonstrate that one surface-mounted 6-axis IMU can identify the location of a punctured chamber with high accuracy. Furthermore, a deployed robot supplies no labeled faults, so puncture detection must be zero-shot. We develop 18 dimensionless and domain invariant pulse response ratios to demonstrate zero-shot puncture detection ability across 3 different soft-robot morphologies and 4 different materials. This study establishes a scalable route toward self-diagnosing soft robotic systems,advancing the pursuit of autonomous resilience in embodied intelligence.

\end{abstract}

\section{INTRODUCTION}

Soft robots are highly compliant, which enables safe interaction with people or allows them to adapt to unstructured environments~\cite{kim_advances_2022}. Yet, they can vary widely in construction, encompassing diverse materials, internal structures, and overall morphologies. For example, pneumatic soft robots, which employ one of many possible actuation approaches, offer a low-cost, reliable option and can still be fabricated from a wide range of elastomers. Each design choice is made afresh for every build; even two robots doing the same job (e.g., gripper) may share neither material nor shape. Consequently, diagnostics are uniquely tuned for each specific robot. Data-driven methods that work well in rigid robotics are not straightforward to adopt because they must be retrained for each combination of material, design, and assembly~\cite{lee_early_2019}.

\begin{figure}[!t]
  \centering
  \includegraphics[width=\columnwidth]{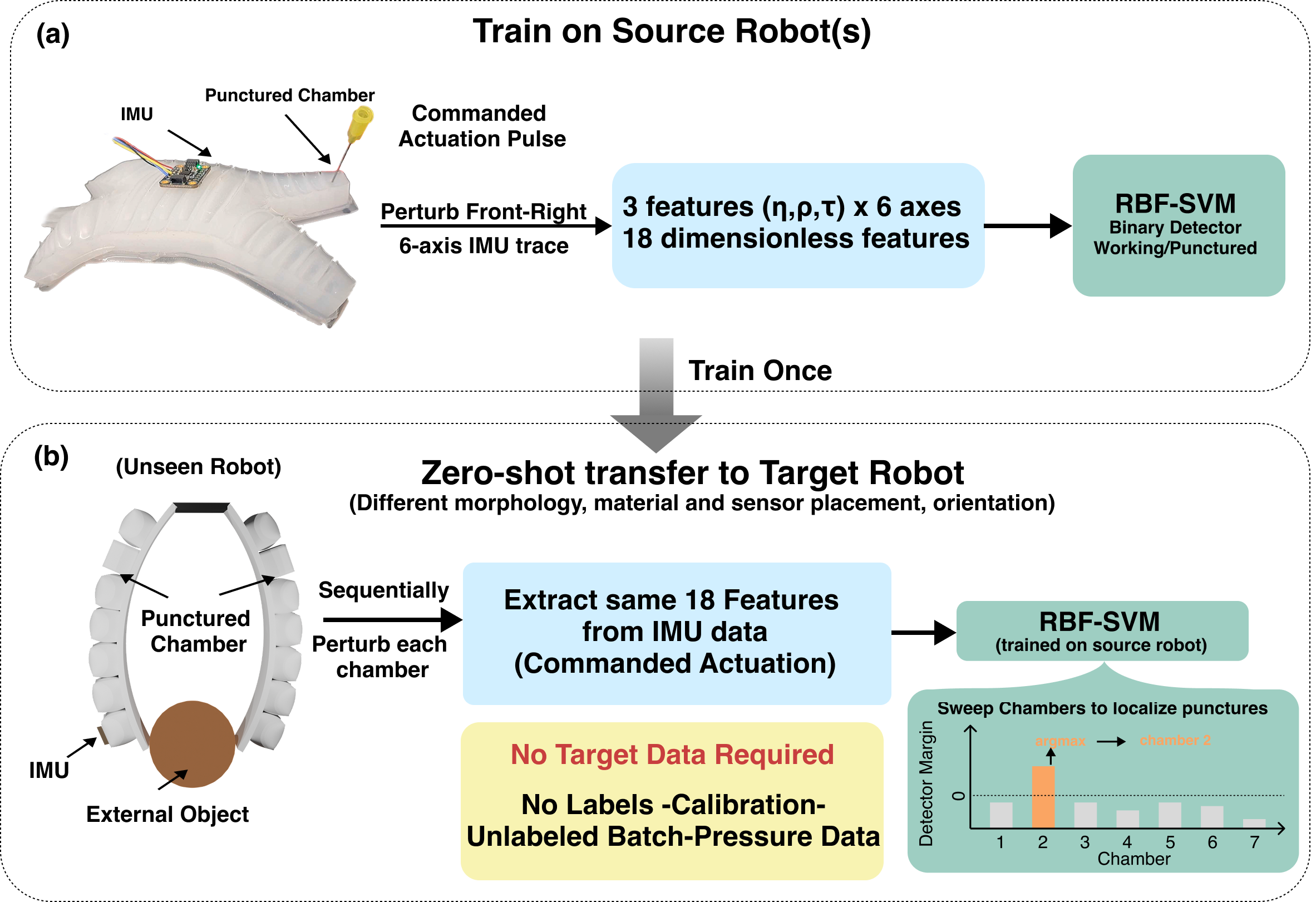}
  \caption{Zero-shot puncture localization. (a)~A source robot trains an
  RBF-SVM on 18 dimensionless within-trace features. (b)~That detector is swept
  over an unseen robot's chambers with nothing taken from it, and the argmax of
  its margin identifies the puncture.}
  \label{fig:teaser}
\end{figure}

The compliance that makes pneumatic soft robots—a widely studied class of soft robots—useful also makes them susceptible to leaks and punctures. This vulnerability can degrade performance, reduce energy efficiency, and compromise safe operation~\cite{10.3389/frobt.2017.00005}. Addressing these challenges requires resilient soft robotic systems with the ability to sense and monitor their own condition. However, conventional sensing approaches pose several challenges for soft-robot self-monitoring. Vision-based methods are constrained by occlusions and limited camera fields of view~\cite{Wang2018}, while embedded sensors can complicate fabrication and increase structural stiffness~\cite{hegde2023sensing}. Moreover, assigning a dedicated sensor to each actuation degree of freedom—for example, one pressure sensor per pneumatic chamber—increases component count, system complexity, and cost as the number of degrees of freedom grows. More fundamentally, fault-detection and isolation methods developed for a particular soft robot often rely on morphology- or material-specific characteristics, limiting their generalizability across robots with different morphologies and material properties.

In this research, we present a zero-shot puncture-detection method for pneumatically driven soft actuators that localizes punctured chambers in robots with previously unseen morphologies or materials. Using only a single low-cost six-axis IMU mounted on the robot’s surface, we capture whole-body dynamics without obstructing the pneumatic pathways or requiring additional labeled data (Fig.\ref{fig:teaser}). Our puncture-detection method exploits the observation that intact and punctured chambers exhibit distinct inertial responses to pneumatic perturbations\cite{prior_icra2026}. Each chamber is sequentially perturbed, and its integrity is inferred from the resulting IMU response. To enable zero-shot transfer, we introduce 18 dimensionless pulse-response ratios, three per inertial axis, that partially normalize the compliance-dependent gain induced by changes in robot morphology and material.

\begin{figure}[t]
  \centering
  \includegraphics[width=\columnwidth]{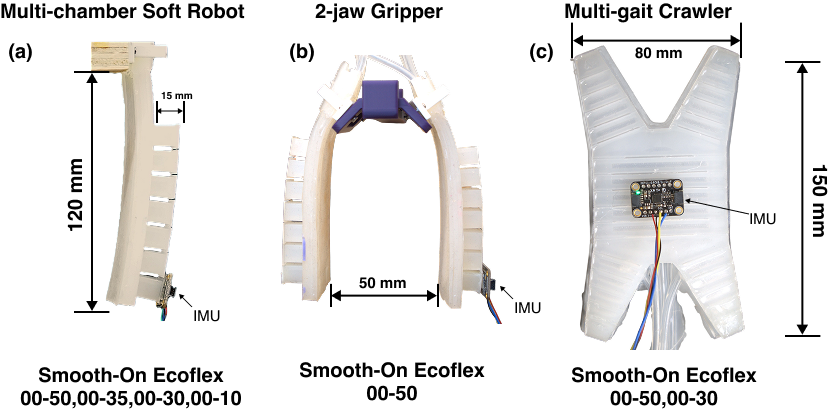}
  \caption{All three morphologies are diagnosed by one surface-mounted 6-axis
  IMU, each chamber addressed individually so the chamber under test is known.
  (a)~Seven-chamber linear bending actuator. (b)~Two-jaw gripper, each opposing
  chamber pair on one valve. (c)~Crawler, four limb chambers and a central one.}
  \label{fig:robot_types}
\end{figure}

To the best of our knowledge, this is the first method to transfer puncture-detection knowledge across soft robots with previously unseen morphologies and material compositions without retraining. We evaluate the proposed method across ten recording domains that comprises of three robot morphologies and four silicone formulations. These include a soft crawler and a two-jaw gripper, neither of which is represented in the training set (Fig.~\ref{fig:robot_types}). We achieve over 94\% accuracy in localizing a punctured chamber in these cases where nothing is taken from target domain.

The main contributions of this work are as follows:

\begin{enumerate} 

\item A lightweight algorithm for detecting punctures and identifying the affected chamber in soft robots with previously unseen morphologies or materials.
\item Three dimensionless, domain-invariant pulse-response ratios that enable zero-shot transfer across robot morphologies and material compositions.
\item A comprehensive dataset of IMU measurements associated with punctures in different chambers, covering three soft-robot morphologies and four silicone formulations. \footnote{Dataset: \href{https://anonymous.4open.science/r/softbot-punctures-TL-34E3}{https://anonymous.4open.science/r/softbot-punctures-TL-34E3}}

\end{enumerate}

\section{Related Work}

\textbf{Damage detection in soft robots.} Identifying punctured chambers is essential for autonomous self-repair. Existing methods add hardware that stiffens the body the design intends to keep
compliant, whether self-healing optical fibres \cite{doi:10.1126/scirobotics.adv7933} or pressure waves timed across fluidic sensors \cite{thuruthel2021soft}. Inter-chamber coupling has been identified as the principal difficulty~\cite{duan2025diagnosing} in localizing failures on multi-chamber pneumatic
actuators. Deshpande et al.~\cite{prior_icra2026} demonstrate that a single external IMU suffices on one actuator. We port their open-sourced detector onto our pipeline and find that it does not transfer well across morphology and material changes.
(\S\ref{sec:negative}).

\textbf{Proprioceptive sensing.} The state of a system can be extracted from a single external sensor and does not necessarily need embedded sensors. For example, Wang et al.~\cite{wang2024sensing} separate actuation-driven and contact-driven deformation by comparing the measured response against the one predicted from the commanded actuation.

\textbf{Pressure-based diagnosis.} A transducer embedded into a chamber can detect fluctuations directly, but that requires a transducer for each chamber~\cite{xavier2022soft}. We demonstrate in this work that one sensor (IMU) can match the performance of pressure sensing as well as transfer to new robot morphologies without any additional training data or labels.

\textbf{Domain generalization.} We evaluate the standard correspondence-free alignments~\cite{coral,subspace_alignment,courty_ot}; test-time methods are not
directly comparable, needing a batch-normalized backbone. All four alignments
fall below the diagonal
correction of \S\ref{sec:problem}. This is consistent with
RevIN~\cite{kim2022reversible}, where instance normalization outperforms more
elaborate techniques. To compare different feature sets we used feature
banks~\cite{lubba2019catch22}, random convolutional
kernels~\cite{dempster2021minirocket}, deep
architectures~\cite{ismailfawaz2020inceptiontime} and a frozen foundation
model~\cite{goswami2024moment}, all of which do well within a domain and lose
accuracy across robots.

\textbf{Dimensionless condition indicators.} Crest, impulse and clearance factors are commonly used for industrial machinery diagnostics~\cite{zhang2024fault}. Despite being gain-invariant, they transfer poorly across different robots
(\S\ref{sec:negative}). The closest prior approach is the decay ratio of a free
response~\cite{randall2021vibration}, and transfer here is decided by where the
ratio is taken. Matania et al.~\cite{matania2022transfer} identify the same
obstacle, the per-machine transfer function between a source model and a new
machine, and remove it by deconvolution which requires new training data from the
target. Where as taking the ratio inside a commanded response cancels the domain specific gain hence requiring no target data.

\section{Problem Formulation}
\label{sec:problem}

A pneumatic soft robot has $C$ independently addressable chambers. A diagnostic
\emph{perturbation} drives one chamber with a short inflating pulse (20 ms), a delay (500 ms), and a
short deflating pulse (20 ms). These values are selected emperically based on response time of solenoid valves. A single 6-axis IMU mounted on the body records the
response. One such cycle yields a \emph{trace} $x \in \mathbb{R}^{6 \times T}$, where T is cycle-time. At most one chamber is punctured. Assume $y \in \{0,1\}$ for the state of the
chamber under perturbation ($0= working, 1= punctured$) and $c^\star \in \{1,\dots,C\}$ for the identity of the punctured chamber.

\textbf{The conventional formulation} asks for a map from an anonymous trace to
$c^\star$ directly, $\hat{c} = g(x)$, trained on traces labeled by which
chamber is damaged.

\textbf{The formulation we adopt} exploits the fact that the schedule is
commanded. Let $u \in \{1,\dots,C\}$ denote the chamber the operator is
perturbing, which is known by construction. A detector $f$ returns a real-valued
margin $f(x) \in \mathbb{R}$, positive when the perturbed chamber is punctured.
Averaging over $n$ traces of perturbing one particular chamber gives a chamber decision, and the
sweep is
\begin{equation}
  \hat{c}^\star \;=\; \operatorname*{arg\,max}_{u \in \{1,\dots,C\}}
  \; \frac{1}{n}\sum_{i=1}^{n} f\!\left(x_i^{(u)}\right),
  \label{eq:sweep}
\end{equation}
where $x_i^{(u)}$ is the $i$-th trace recorded while perturbing chamber $u$.
The sweep is where each chamber is sequentially perturbed and its inflation and deflation data is collected to perform a binary test for punctures.
\eqref{eq:sweep} requires no localization label, since $f$ is trained only on the binary question and on
robots other than the target. The classification uses \textsc{argmax} so the punctured chamber is the one with the highest change between working and puncture. This is why
the sweep does not compound the detector's per-trace error rate
(\S\ref{sec:sweep}). The same reduction lets one detector serve robots with different numbers of
actuated chambers.

We separate methods by the \emph{tier} of what they require from the target
robot: nothing at all (zero-shot), one unlabeled batch (UB), one healthy calibration (all chambers working or non-punctured) recording available at installation (HC), or $k$ labeled traces per class. Only the last requires deliberately damaging the deployed robot, so we treat it as unavailable. Our results are zero-shot or unlabeled unless stated otherwise.
The unlabeled tier is reached throughout by one operation, which we call the
\emph{diagonal correction}: each feature is shifted and scaled by the mean and
variance it takes on one unlabeled batch from the target.

\section{Method}
\label{sec:method}

\subsection{Preprocessing}

The IMU streams six channels at $24$\,Hz, three accelerometer and three
gyroscope, and acquisition delivers one \emph{trace} per perturbation cycle:
$x \in \mathbb{R}^{6 \times 191}$. A trace does not refer to a continuous stream. Its boundaries are set by the commanded schedule so the trace length is not a hyperparameter and consecutive traces do not overlap. No filtering, spectral transform or denoising is applied. \emph{As-recorded} is the untouched trace and
\emph{aligned} applies both steps. 

\textbf{Schedule alignment.} The interval between the two response bursts (inflation-delay-deflation) differs
between recording sessions, from $37$ samples on one build to $69$ on another.
Windows are time-warped onto the majority spacing of $66$ samples and cropped to a
common $182$, making trace-relative features comparable across domains.

\textbf{Mean-centering.} Each trace is centered per axis to separate the static and dynamic components from the perturbation response. The static component is the resting posture defined by the direction of gravity. 

Within a given robot, the mean accelerometer values along the x, y, and z axes strongly separate punctured and healthy traces. However, this static component generalizes poorly, with performance decreasing across robots and after actuator remounting. Removing it is therefore essential for transferring unit-dependent representations. Alignment and mean-centering improve sweep accuracy on catch22 performance as well, but provide no improvement for the pulse-response ratios, which do not encode the static component.

\subsection{Dimensionless representation}
\label{sec:repr}

For axis $a$ of a trace $x(1{:}L)$, let
$e_a(t) = \lvert x_a(t) - \bar{x}_a \rvert$ be the mean-removed rectified
deviation, whose local maxima are spaced a half period apart. Let $t_1 = \operatorname*{arg\,max}_t e_a(t)$ be its largest peak, and
$t_2 = \operatorname*{arg\,max}_{t > t_1 + \delta} e_a(t)$ be the next largest peak
following an exclusion gap $\delta$ of four samples. With
$m = \lfloor (t_1 + t_2)/2 \rfloor$, the three features per axis are
\begin{equation}
  \rho_a = \frac{e_a(t_2)}{e_a(t_1)}, \quad
  \eta_a = \frac{\sum_{t \ge m} e_a(t)}{\sum_{t < m} e_a(t)}, \quad
  \tau_a = \frac{t_2 - t_1}{L},
  \label{eq:ratios}
\end{equation}
This gives us $3 \times 6 = 18$ dimensions: a \emph{peak-decay ratio}
$\rho_a$, a \emph{rectified-response ratio} $\eta_a$ and a \emph{normalized peak
separation} $\tau_a$ per axis. The detector uses $\log(1 + \emph{ratio})$ since the ratios can reach close to 0.

$\rho_a$ and $\tau_a$ are bounded by construction: $\tau_a$ is a fraction of the
trace length, and $\rho_a$ compares two peaks of one response, so both stay of
order one (for $\rho_a$, median $0.61$ with the largest value only $1.6\times$
median). Boundedness is what matters here, because a feature that cannot take an
extreme value standardises to a symmetric spread in which every trace
contributes comparably to the kernel distance. $\eta_a$ has no ceiling, being a
ratio of sums whose largest value is $13\times$ its median at a skewness of
$1.89$, and standardising that tail inflates the scale until a few traces
dominate every distance the SVM measures while the rest compress together. The
logarithm is applied for that reason, cutting $\eta$'s skewness to $0.69$ and
leaving the bounded pair unchanged.
\begin{figure}[t]
  \centering
  \includegraphics{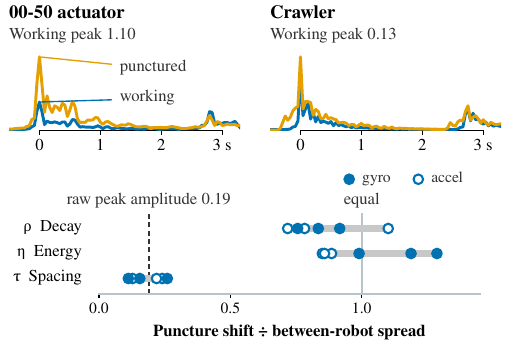}
  \caption{ Variation of features due to punctures vs variation of features due to change in body 
  }
  \label{fig:gain}
\end{figure}
Transfer is another reason to use a logarithm of the ratios. A change in material, payload or shape typically ends up appearing as an amplitude gain in the energy ratios \eqref{eq:ratios}. This multiplicitave gain becomes, an additive offset once
we take the logarithm. Across the ten domains the between-robot coefficient of variation of mean
$\eta$ falls from $0.203$ to $0.134$, while $\rho$ and $\tau$,
move from $0.071$ to $0.058$ and $0.310$ to $0.284$ respectively. The diagonal correction
of \S\ref{sec:problem} removes an additive offset too, which is why the logarithm perfoms better with no target data (Table~\ref{tab:collapse}). 

\begin{figure}[t]
      \centering

      \includegraphics[width=0.9\linewidth]{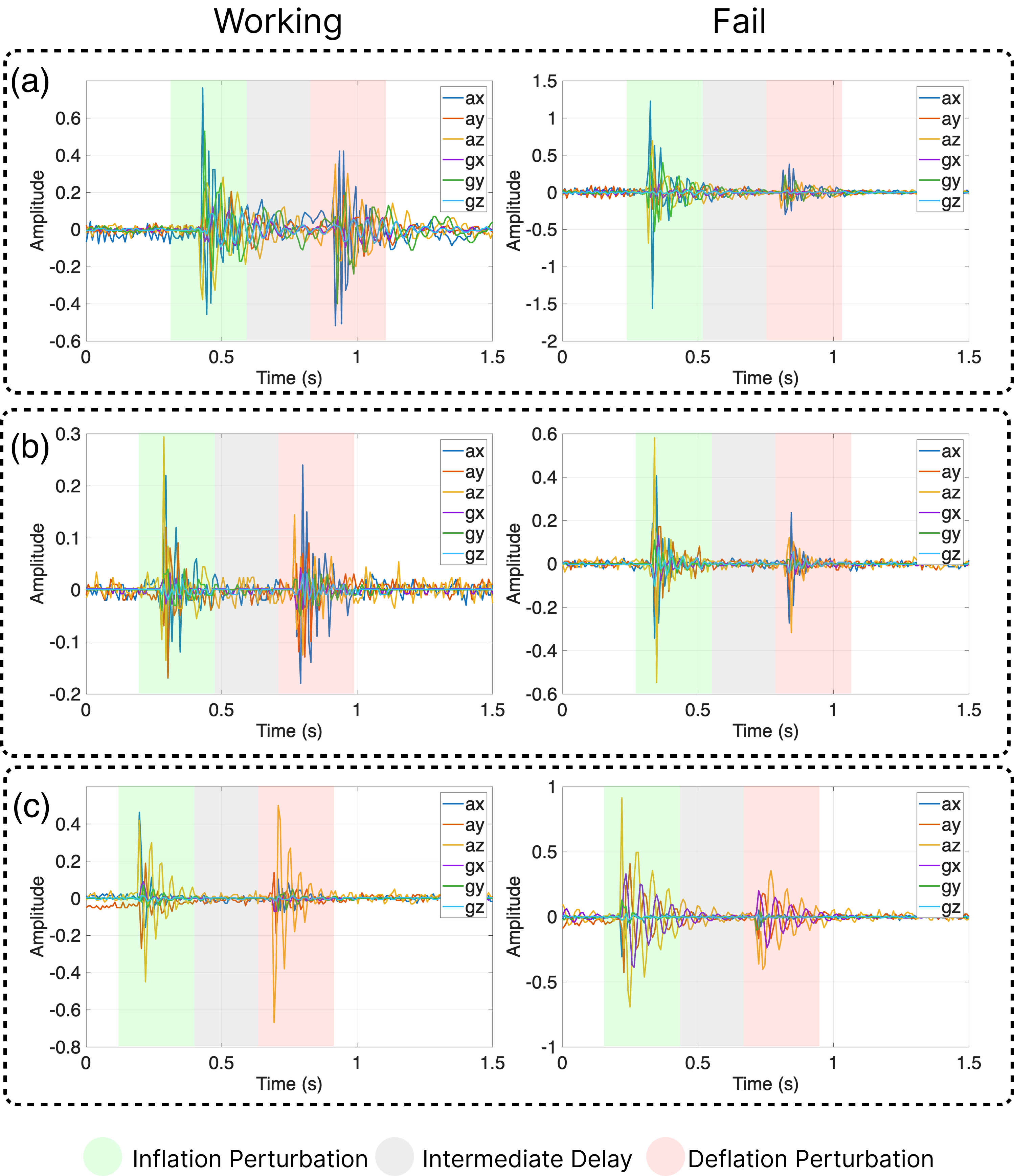}
      \caption{Single IMU trace of working and punctured (fail) case for (a) free-hanging 00-30 multi-chamber actuator (b)00-50 2-jaw gripper (c) 00-50 multi-gait crawler robot }
      \label{fig:DataViz}
   \end{figure}

These features are motivated by the mechanics of a soft actuator: in a free
decay the logarithm of the ratio of successive peaks is the logarithmic decrement
and their spacing is half the damped period~\cite{randall2021vibration}. The trace carries a commanded inflation
and a commanded deflation, and $t_2$ is the largest time between consecutive peaks not including the
inflation deflation gap. 
A sealed chamber is an air spring, so venting it changes its stiffness and
opens a dissipation path. The actuator rings lower and oscillations decay sooner, irrespective of the
pressure delivered by the pulse. In classical vibration analysis $\rho_a$ and $\tau_a$ can be combined into a damping ratio $\zeta$.A damping ratio would be convenient, but it is defined per cycle: the logarithmic decrement $\ln(e_a(t_1)/e_a(t_2))$ measures amplitude lost per oscillation, so forming it normalises away the oscillation period itself. That period is the body's own timescale, set by its stiffness, and it is part of what separates a puncture from a change of silicone, since both soften the structure and both slow the ring. We therefore keep decay and timing as separate features rather than collapsing them into one dimensionless damping number.

For a robot made with a material of different stiffness, payload or link geometry acts as a gain,
$x_a \mapsto \alpha x_a$, which leaves $t_1$, $t_2$ and $m$ untouched, Therefore, $\alpha$
cancels in $\rho_a$ and $\eta_a$. Similarly, $\tau_a$ is also unaffected. Every feature in
\eqref{eq:ratios} is a ratio taken inside one trace, so the family is
dimensionless by construction and needs no target-domain statistics.

A new body is not purely a shift in gain as shown in Fig.~\ref{fig:gain}. Calculating ratio of the extent to which a puncture changes a feature within one robot by its spreads between robots, the raw first-peak amplitude scores $0.19$ and cannot
transfer; the ratio raises that about fourfold, to a median of $0.81$, but only
three of the eighteen clear $1$, the value at which the two move it equally.
Silicone is viscoelastic, so a change of durometer affects the loss modulus as well
as the stiffness, shifting the same damping and frequency. A new
body, therefore, alters the character as well as amplitude of pulse response. Both of these variations are used in our detector.


\textbf{Comparison of Representations.} \eqref{eq:ratios} We deploy a logarithm of the 
\emph{pulse-response ratios}, $18$-d. Sweep results for the same $18$ dimensions
without the logarithm are reported in Table \ref{tab:collapse} alongside it as an ablation. Three further sets are our own constructions and none is standard. The \emph{response-time profile} is $42$-d: seven times per axis, namely onset, the instants at which $50\%$ and $90\%$ of the rectified energy has been recorded, the peak, and the centroid, spread and inter-quartile width of the energy in time. \emph{Pulse-response ratios $+$ arrival time} is $24$-d, the $18$ logged ratios plus the six per-axis $50\%$ energy-arrival times $t_{50}$. It isolates the contribution of $t_{50}$ (\S\ref{sec:independence}). The \emph{pooled invariant feature bank} is $111$-d and is a deliberately over-inclusive test for invariance: it concatenates five families that are each invariant to a gain by construction, namely magnitude ($10$), cross-axis correlations and eigenvalue fractions ($25$), gravity-frame tilt and spin ($10$), the response-time profile ($42$) and scale-normalized shape ($24$). We run these against classical condition indicators ($36$-d: crest, impulse, clearance and shape factors with skewness and kurtosis~\cite{zhang2024fault}) and catch24 (catch22~\cite{lubba2019catch22} plus the mean and standard deviation of the trace).

\subsection{Detector}

A per-feature standardizer feeds an RBF-kernel support vector machine
($C\!=\!10$, $\gamma$ = scale), held identical across every comparison so
that differences isolate the representation, the adaptation or the decision unit. The model is shallow because the effective sample size is seven independent physical systems rather than $9{,}731$ traces, roughly a hundred traces describe one perturbation of one chamber, so sample size and not capacity is the binding constraint (\S\ref{sec:negative}).

\section{Experimental Setup}
\label{sec:setup}

\textbf{Robots and  materials} The ten datasets were captured on three robot morphologies and four silicone formulations across seven independently fabricated physical systems (Fig.\ref{fig:robot_types}). We used a single 6-axis IMU (MPU-6050) and include  $9{,}731$ labeled traces. Four datasets use a seven-chamber linear bending actuator cast in Ecoflex 00-50 (Fig.\ref{fig:robot_types}a), with one experimental factor varied at a time: freely hanging from the testbed replicated from \cite{prior_icra2026} (reference condition), operating with two failed chambers, contacting a fixed object at the tip, or mounted horizontally. Three additional datasets use the same actuator geometry with different material or loading conditions: Ecoflex 00-35 with an 18,g tip payload and freely hanging actuators cast in Ecoflex 00-30 and 00-10. Together, these datasets span the durometer range considered in \S\ref{sec:negative}.

The remaining three datasets evaluate generalization across robot morphologies. The first two comprise a crawler actuated by four limb chambers and a central chamber (Fig.\ref{fig:robot_types}c), fabricated using Ecoflex 00-30 and 00-50. The third comprises a two-jaw gripper formed by two opposing linear bending actuators, as described above, whose chambers share a single pneumatic supply line (Fig.\ref{fig:robot_types}b). This platform provides the most stringent evaluation of the sweep's chamber-independence assumption (\S\ref{sec:independence}). The data is collected while the gripper grasps an external object. Punctures were introduced using a 2-mm circular-profile needle.

Although not exhaustive, these scenarios span materials and morphologies commonly used in pneumatic soft robotics, providing a practical and representative evaluation of the proposed pipeline's robustness and zero-shot generalization. Fig. \ref{fig:DataViz} visualizes a single IMU trace for working and punctured case for 3 different robot morphologies.

\textbf{Protocols.} \emph{Single-source} training uses only the free-hanging 00--50 actuator. \emph{Rotating LODO} trains on robots with the same material and morphology, so those folds vary recording condition only. \emph{Grouped LODO} removes every domain from one build, leaving seven independent systems that differ in morphology or material: bending actuators in 00--50, 00--35, 00--30 and 00--10, crawlers in 00--30 and 00--50, and a 00--50 gripper. \emph{Zero-shot} provides no target-domain training data, while \emph{in-domain} uses five-fold cross-validation within each domain and is reported only for comparison. Balanced accuracy is used throughout.

\textbf{Statistical power.} Across the eight sweepable domains the $95\%$  confidence half-width of a paired per-domain difference has median $0.12$, ranging from $0.10$ to $0.27$ across method pairs. We adopt $0.12$ as a resolution floor, so a gap below it is one whose interval typically includes zero at this sample size. It serves the role a critical difference serves in multi-dataset classifier comparisons~\cite{1248547.1248548}: a single indicative threshold, not a substitute for testing a specific pair. Under rotating LODO, no pairwise difference between representations exceeds this threshold. 

\section{Results}
\label{sec:results}

\textbf{Anonymous localization does not transfer.} Localizing the punctured chamber from an anonymous trace (\S\ref{sec:problem}) fails across all tested representations. On a held-out two-jaw gripper with seven pneumatic chambers, accuracy ranges from $0.111$ to $0.351$, compared with a chance level of $1/8=0.125$ (including the all chambers healthy class). In contrast, sweeping the same detectors across chambers achieves perfect accuracy. A label-free rule naming the chamber furthest from its own healthy template falls below chance for catch24, the response-time profile and the pooled invariant bank, and clears it only for the two ring-down sets. Because fault-induced displacements are small relative to inter-chamber variation, each chamber's response identifies which chamber was actuated rather than which chamber is damaged; these coincide only under a controlled actuation schedule. Target-domain labels resolve this ambiguity: a prototypical network achieves $0.867 \pm 0.128$ accuracy using one labeled example per chamber. However, obtaining such labels requires deliberately damaging the deployed robot. Following subsections discuss zero-shot results when the 2-jaw gripper dataset is left out.

\subsection{Zero-shot deployment}
\label{sec:scorecard}

A robot deployed in service cannot provide labels or a calibration set. In worst case ,it can only provide a perturbation sweep of each chamber. We evaluate each representation under progressively more demanding conditions while consistently using chamber-level localization as the unit of assessment, ensuring that no method benefits from aggregation unavailable to others. These conditions define the three tiers discussed earlier and their evaluation is reported in Table~\ref{tab:collapse}: held-out robot (zero-shot), unlabeled batch (UB), and one healthy calibration available at installation (HC).

Under the assembled evaluation demands (zero-shot and UB), our representation is outperformed by the pooled invariant bank in two settings and by $t_{50}$ in all three. Only one setting separates the dimensionless representations by more than the performance floor; from a single source robot we trail by $0.161$, narrowing to $0.109$ once every method has the unlabeled batch. The ranking changes for the HC tier: the ratio-based representation correctly localizes every chamber, as does catch24 with per-window normalization. In comparison, the pooled invariant bank localizes four chambers, while the representation that led across all assembled demands localizes three.

With the training budget held near
$360$ traces the goal of added robots is to increases variance in the data set. The pulse ratios achieve $0.838$
from one source and gain only $0.073$ with the added traces, while catch24 starts near chance and
gains $0.377$. The pooled invariant bank overperforms for three sources and the
response-time profile at five.

The strictest demand is zero-shot, one source robot and nothing from the target. Under this tier,
catch24 and the classical condition indicators localize the wrong chamber to be punctured one about half
the time, at $0.498$ and $0.500$. The pulse-response ratios we propose perform better than
them at $0.749$ but trails both the pooled invariant bank's $0.811$ and the $t_{50}$
variant's $0.910$, with the response-time profile at $0.731$. Rotating the
held-out robot to 2-jaw gripper increases the pulse-response ratios to $0.939$ and catch24 to $0.891$. This $0.939$
is $1.000$ on seven of the eight domains that we sweep and $0.521$ on the softest
silicone (00-10), where the pooled bank, the $t_{50}$ variant and catch24 all achieve
$1.000$.
Testing on an unlabeled batch catch24 increases to $0.968$ while the pulse-response ratios decrease slightly, to $0.890$, consistent with standardization and validating some of the same correction the logarithm does. 

\textbf{Model generalizability.} Across the three tiers of
\S\ref{sec:problem} namely zero-shot, UB and HC,  we achieve
$0.939$ puncture detection accuracy on zero-shot tier and gain nothing from adding more information from target domain. Adding an unlabeled
batch, UB tier,  decreases it to $0.890$. A healthy calibration, HC tier, decreases to $0.872$, both within the performance floor, so it is the one representation the tiers neither help nor harm. catch24
behaves in the opposite way, rising from $0.891$ to $0.968$ once an unlabeled batch is provided (UB). Calibrating on a healthy recording (HC) does not improve performance any further and costs the two widest models, MOMENT-385M and MiniRocket + ridge,  which fall to $0.945$ and $0.431$.

\subsection{Sweep results}
\label{sec:sweep}
\label{sec:independence}

Holding out an entire physical robot morphology and material rather than a single dataset, leaving six
independent systems, costs the ratios little: the assembled sweep moves from
$0.939$ to $0.890$, inside the floor, and catch24 reaches $0.937$ under the same
protocol.

The \textsc{argmax} operation avoids this compounding effect. Seven independent chamber tests, each with an accuracy of $0.968$, yield a joint accuracy of only $0.798$, whereas the sweep achieves $0.939$. This advantage arises because ranking-based decisions are invariant to offsets shared across chambers, while seven independently applied thresholds are not. The source-robot results exhibit similar trend, indicating that diversity can compensate for limited representational invariance.

\begin{figure}[t]
  \centering
  \includegraphics{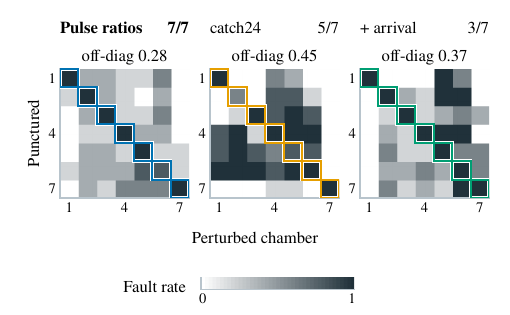}
  \caption{Fraction of traces on which the perturbed chamber (column) reads as
  faulty while the punctured chamber is the row.}
  \label{fig:selectivity}
\end{figure}

The sweep identifies a punctured chamber in a robot from recordings made on intact ones,
presuming that puncturing chamber $c^\star$ does not change how the remaining
chambers respond. On the same multi-chamber bending actuator fabricated from 00-30, each chamber was punctured in turn and all seven perturbed for five consecutive repetitions with that puncture in place. e.g. perturb all the chambers for 5 times one after other when chamber 1 is punctures. This gives $5*7*7=245$ traces across seven chambers. The detector trains on all the other domains. It has never seen this actuator and takes no statistics from the recording, so this sweep is zero-shot on the same terms as the assembled columns in Table \ref{tab:collapse}. Training instead on the robot's own labeled traces and normalizing on the recording is reported separately, as a same-robot control.

Ranking the averaged margin across the seven chambers recovers the punctured one
in all seven cases for the pulse-response ratios, and for catch24 once each trace
is normalized by its own statistics. It recovers six for the response-time profile
and for the frozen foundation model, five for catch24 as recorded, and four for
the pooled invariant bank. Where the perturbed chamber is the punctured one the
detector fires on $0.971$ of traces, so the sweep holds on a genuine
multi-chamber recording and not only on the assembled one.
Fig.~\ref{fig:selectivity} shows where each alarm lands, though the thresholded
rates it displays do not by themselves reproduce those chamber counts: the pooled
bank has the quietest off-diagonal of the five, $0.267$ against our $0.281$, and
still places only four chambers, the sweep ranking a continuous margin rather
than a thresholded rate. The pulse-response ratios exhibit a nearly saturated diagonal and low off-diagonal responses. Incorporating $t_{50}$ yields a perfect diagonal response but increases the off-diagonal response to $0.371$, the second-highest value observed. A stronger diagonal response indicates accurate identification of the perturbed chamber state in the presence of a punctured chamber.

\begin{figure}[t]
  \centering
  \includegraphics{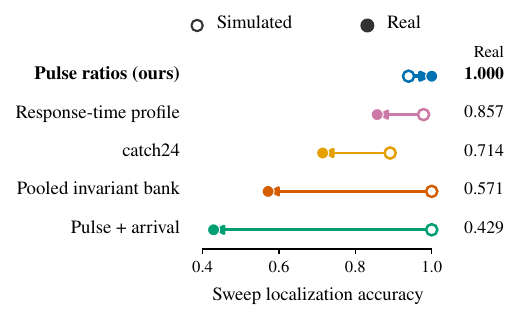}
  \caption{Assembled sweeps (open marks) against one recorded sweep (filled)}
  \label{fig:protocol}
\end{figure}

To the best of our knowledge, all sweep data reported in the literature—and all sweep data in this paper except the dataset presented here—are simulated. During physical data collection, only one chamber is punctured at a time and perturbed repeatedly for (n) trials. The puncture is then sealed, and the procedure is repeated for the next chamber. During a simulated sweep data are generated by assembling traces from separate experimental cases into a composite sweep containing traces for all seven chambers. Fig.~\ref{fig:protocol} measures what that assumption costs. Appending the energy-arrival time $t_{50}$ to the pulse-response ratios tops the simulated sweep at $1.000$ against the ratios' $0.939$, and then places three of seven chambers on the real robot against the ratios' seven. The cause is measurable: $t_{50}$ carries a chamber-dependent offset, reaching $0.64\times$ the fault shift on the softest silicone against $0.10$--$0.22\times$ elsewhere, so intact chambers actuate and the argmax is spoiled. Centering $t_{50}$ across axes within each trace confirms the diagnosis, cutting the off-diagonal rate to $0.224$ and recovering the real sweep to $0.857$, still short of the ratios alone.

Independence itself is established less firmly. Intact chambers trip the detector
on $0.281$ of their traces, and a probe predicting which chamber is punctured
from an intact chamber's response alone reaches $0.294$ against a chance level of
$0.167$. The residual is flat in the separation between the perturbed and
punctured chambers. This means each
punctured-chamber condition is a separate recording with no all-chambers healthy
control to subtract, so it is confounded with session drift. The punctured
chamber is nonetheless recovered in all seven cases.

\subsection{Comparing State of the art techniques}
\label{sec:negative}

\textbf{Richer alignment.} If a change of material rotated the feature
covariance, full-covariance alignment should perform better than the diagonal correction. It
does not on any of the five shift axes. Averaging over the four representations
the diagonal correction scores $0.923$ against $0.821$--$0.897$ for entropic
optimal transport, CORAL, ZCA whitening and subspace alignment. Optimal transport
comes closest, approaching the diagonal method as its regularization rises,
which cannot be chosen without target labels. Its gain is axis-dependent,
$+0.007$ on material against $+0.247$ on orientation.

\textbf{Per-trace collapse.} With target statistics withheld, three methods that share no architectural
assumption all land on exactly $0.500$ per trace on an unseen body: a
144-dimensional feature bank, a 10\,000-kernel random convolutional transform
and a deep residual CNN. This occurs only under the as-recorded pipeline and
only on the material axis, where the aligned pipeline instead reaches $0.864$.
The collapse is therefore a property of the preprocessing rather than of the
shift. The feature cloud translates and
rescales between domains while class structure is preserved, so the boundary
stays where the source cloud was. The diagonal correction repairs that,
recovering detection to $0.923$ for catch24 and $0.966$ for the response-time
profile but only $0.778$ for the ratios, which are already scale-free, so
re-estimating a scale injects noise rather than removing it.

\textbf{Chamber identity is not enough for generalizability.} Quoting only
those per-trace figures would set our aggregated result against the baselines'
unaggregated ones, so Table~\ref{tab:collapse} gives every method the sweep at
matched tiers rather than at each one's own best. Aggregating a perturbation's
traces into a chamber decision moves every method by between $-0.022$ and
$+0.047$: averaging suppresses the variance of a margin, not its bias, and what
an unseen body inflicts is a bias.

Given nothing from the target, seven methods clear $0.90$ including our own, three sit between $0.80$ and $0.90$ and the rest fall to $0.64$ and
under, against a chance floor near $1/7$. The unlabeled batch presents different results: catch24 gains
$0.077$ while the working-only family collapses, OC-SVM from $0.642$ to $0.176$
and the autoencoder from $0.577$ to $0.351$. 
. Baselines are catch22~\cite{lubba2019catch22}
plus the trace mean and standard deviation,
MiniRocket~\cite{dempster2021minirocket}, MOMENT~\cite{goswami2024moment}, a
one-class SVM~\cite{scholkopf2001oneclass}, an isolation
forest~\cite{liu2008isolation}, RevIN~\cite{kim2022reversible} and the
autoencoder of~\cite{prior_icra2026}; the spectrogram CNN lacks a
leave-one-domain-out sweep at these tiers.

\begin{table}[t]
\caption{Sweep localization under rotating leave-one-domain-out, ten traces
averaged per chamber.}
\label{tab:collapse}
\centering
\footnotesize
\setlength{\tabcolsep}{3.1pt}
\begin{tabular}{@{}llccc@{}}
\toprule
 & & \multicolumn{2}{c}{assembled} & recorded \\
\cmidrule(lr){3-4}\cmidrule(lr){5-5}
Method & Family & zero-shot & {\footnotesize+\,UB} & HC \\
\midrule
\textbf{Pulse-response ratios} & 18-d, ours & \textbf{0.939} & 0.890 & \textbf{7/7} \\
\quad{}without the log  & 18-d                & 0.891 & 0.881 & \textbf{7/7} \\
\addlinespace[1pt]
Pooled invariant bank   & 111-d               & \textbf{1.000} & 0.998 & 4/7 \\
Response-time profile   & 42-d                & 0.979 & \textbf{0.999} & 6/7 \\
Pulse-resp. $+$ arrival & 24-d                & \textbf{1.000} & 0.946 & 3/7 \\
\addlinespace[1pt]
MOMENT & frozen 385\,M & 0.989 & 0.993 & 6/7 \\
catch24                 & feature bank        & 0.891 & 0.968 & 5/7 \\
\quad{}+ RevIN          & instance norm.      & 0.958 & 0.971 & \textbf{7/7} \\
MiniRocket + RevIN      & instance norm.      & \textbf{1.000} & 0.996 & 4/7 \\
classical cond. indic.  & dimensionless, 36-d & 0.805 & 0.813 & 1/7 \\
MiniRocket + ridge      & random kernels      & 0.636 & 0.685 & 3/7 \\
OC-SVM                  & working-only        & 0.642 & 0.176 & 5/7 \\
FCN-AE & prior work     & 0.577 & 0.351 & 3/7 \\
IsolationForest         & working-only        & 0.577 & 0.305 & 5/7 \\
\bottomrule
\end{tabular}

\end{table}

\textbf{Greater capacity.} Capacity does not substitute for the right
invariance, with one exception. Given the same sweep, the random-kernel
transform and the working-only autoencoder localize a held-out robot far below
the $18$-dimensional vector, at $0.636$ and $0.577$ against $0.939$. The frozen
$385$M-parameter foundation model is the exception: it reaches $0.989$ with
nothing from the target, above our $0.939$ though within the floor, its
per-trace transfer already $0.926$ against our $0.917$, and it places six of
seven on the recorded robot. It needs a GPU, $385$M parameters and a $6144$-dimensional
embedding to get there, where our 18 dimentional feature set reaches similar performance.

\textbf{Autoencoders} Our detector builds
on~\cite{prior_icra2026}, a working-only autoencoder thresholded on a held-out
healthy split. It performs well in-domain ($0.990$) but survives no change of body
at any unit, reaching $0.623$ per trace, $0.625$ per chamber and $0.577$ by sweep
at its best label-free tier. Per-trace AUROC is $0.81$ so the classes stay separable. The operating point fails to transfer, thereby aggregation cannot repair it.
A threshold in the wrong place stays there however many traces are averaged. This family is the one the diagonal correction
\emph{harms}, dropping the autoencoder to $0.351$ and OC-SVM to $0.176$ by sweep,
with only a per-robot healthy calibration recovering them ($0.787$). 

\textbf{Different models} Crossing representations and detectors yields mixed results. With the classifier fixed, replacing prior vibration features with our 18 ratios improves performance from 0.776 to 0.891. However, these ratios degrade the prior method’s autoencoder (0.577→0.446) and one-class SVM (0.642→0.267), while only modestly improving its isolation forest (0.577→0.641). Thus, the gain arises from jointly selecting the representation and detector used in our method.

\textbf{Scale-invariance.} Classical dimensionless condition indicators
(crest, impulse, clearance and shape factors with skewness and kurtosis, 36
features) are gain-invariant by construction, so that property alone might be
expected to predict transfer, but it does not. They match the dimensionless
ratios
in-domain, $0.994$ against $0.984$, yet localize a held-out robot at $0.805$
against $0.939$, and fall below even the unit-carrying catch24
($0.718$ against $0.812$ zero-shot from four sources). On the recorded robot they
place one chamber of seven, at chance and the worst we ran there. What separates
the methods here is what ratios are computed and not how much capacity
computes it.

\textbf{Different Materials.} Two builds isolate the durometer, 00-30 and 00-10 carrying no payload, where the earlier 00-35 comparison had varied silicone and payload together. Training on all four 00-50 domains, the pooled invariant bank detects at $0.978$ on 00-30 and $0.835$ on 00-10 with one healthy calibration recording ($0.981$ and $0.784$ with an unlabeled batch). Detection degrades with the gap, about two points for a twenty-point step and fourteen for a forty-point one, the two soft builds transfer to each other at $0.97$--$0.98$, and each is fully detectable in-domain ($0.99$--$1.00$).

\textbf{Instance normalization.} Reversible instance normalization~\cite{kim2022reversible} standardizes each trace using per-channel statistics and is therefore a strong label-free baseline. Across eight held-out domains, it improves catch24+SVM from $0.939$ to $0.958$ and MiniRocket from $0.636$ to $1.000$, exceeding our $0.939$ assembled-sweep result. However, its catch24 gain under our harness is comparable ($0.891$ to $0.939$), suggesting sensitivity to target resampling. Conceptually, it supports our ratio-based mechanism and composes with it, although the \mbox{+,UB} variant provides little additional gain. Results are mixed on the HC (catch24: $7/7$; MiniRocket: $4/7$) and degrade under single-source transfer (catch24: $0.214$; InceptionTime: $0.464$ versus ours: $0.749$). Thus, the key distinction is robustness to limited source diversity rather than peak accuracy under favorable source pools.




\section{Limitations}
\label{sec:limits}

The method we propose is an on-demand self-test rather than a passive monitor. i.e. the robot will need to undergo perturbation sweep when puncture detection needs to be performed. Also, the puncture detection currently needs to be triggered externally. Each chamber must be individually actuatable and identifiable. A robot whose chambers are connected to one valve, or whose controller cannot report which chamber it actuated, supplies no $u$ for \eqref{eq:sweep} to range over; the constraint is on the actuation hardware, not the pneumatics, the gripper here sharing one supply line yet still driven chamber by chamber. While our method can identify a punctured chamber it cannot precisely locate puncture on a chamber. We evaluate our pipeline only on 3 different morphologies and 4 different materials from same family. The dataset we used mainly consists data when a single chamber fails. Further testing is required to assess model generalization on different soft robots. Furthermore, our method assumes faults are discrete punctures, not the gradual micro-leak and fatigue degradation that dominates a long-lived robot's failure distribution, every recording comes from one test setup, and real punctures vary in size in ways our controlled cuts do not replicate.

\section{Conclusion}

This paper presents a generalizable puncture detection framework for pneumatic soft robots using only one low-cost IMU. Zero-shot generalization is achieved through 18 pulse response ratios which cancel out the compliance gain a new material or morphology introduces. We demonstrate this on 3 different soft robotic designs fabricated from 4 different material. We also provide a comprehensive analysis with state-of-the-art domain generalization models.

{
\bibliographystyle{IEEEtran}
\bibliography{ref}
}

\end{document}